%% file: main.tex
\documentclass[10pt,twocolumn,letterpaper]{article}

\usepackage{cvpr}              
\input{preamble}
\definecolor{cvprblue}{rgb}{0.21,0.49,0.74}
\usepackage[pagebackref,breaklinks,colorlinks,allcolors=cvprblue]{hyperref}

\def\confName{CVPR}
\def\confYear{2027}

\title{Identifying Semantic Changes Across Arbitrary Resolutions}

\author{
Yuan Luo\textsuperscript{1},
Shutao Li\textsuperscript{1},
Bin Sun\textsuperscript{1},
Puhong Duan\textsuperscript{1,*}
\\
\textsuperscript{1}School of Artificial Intelligence and Robotics,
Hunan University, Changsha, China
\\
{\tt\small *Corresponding author: puhong\_duan@hnu.edu.cn}
}

\begin{document}
\maketitle
\input{sec/0_abstract}    
\input{sec/1_intro}

\input{sec/2_formatting}

\input{sec/3_finalcopy}
\input{sec/4_experiment}

{
    \small
    \bibliographystyle{ieeenat_fullname}
    \bibliography{main}
}

\end{document}

%% file: sec/0_abstract.tex
\begin{abstract}
Remote sensing semantic change detection (SCD) aims to simultaneously identify changed regions and recognize their semantic transitions from bi-temporal images. Existing SCD methods typically assume that the two observations share identical spatial resolutions, which limits their applicability in practical scenarios involving different sensors, platforms, or imaging conditions. Resolution variations may alter object appearances and spatial details across temporal observations, leading to inconsistent semantic representations, distorted change responses, and unreliable semantic transition predictions. This paper introduces the task of identifying semantic changes across arbitrary resolutions, where bi-temporal remote sensing images may exhibit arbitrary resolution variations. To address this problem, a unified framework is proposed by exploiting the complementary characteristics of foundation-model priors and task-specific representations. Specifically, the Semantic Fusion Module (SFM) integrates task-specific representations with resolution-consistent semantic priors to alleviate semantic representation discrepancy. The Change Enhancement Module (CEM) incorporates complementary change information to refine change representations by suppressing resolution-induced distortions while preserving genuine temporal variations. Furthermore, the Semantic-Change Calibration Module (SCCM) establishes bidirectional interactions between semantic and change representations to improve their consistency for reliable semantic change identification. Extensive experiments on three semantic change detection benchmarks under both seen and unseen resolution variations demonstrate that the proposed framework consistently outperforms existing approaches, validating its effectiveness in identifying semantic changes across arbitrary resolutions.
\end{abstract}

%% file: sec/1_intro.tex
\section{Introduction}
\label{sec:intro}

\begin{figure}[t]
    \centering
    \includegraphics[width=0.95\linewidth]{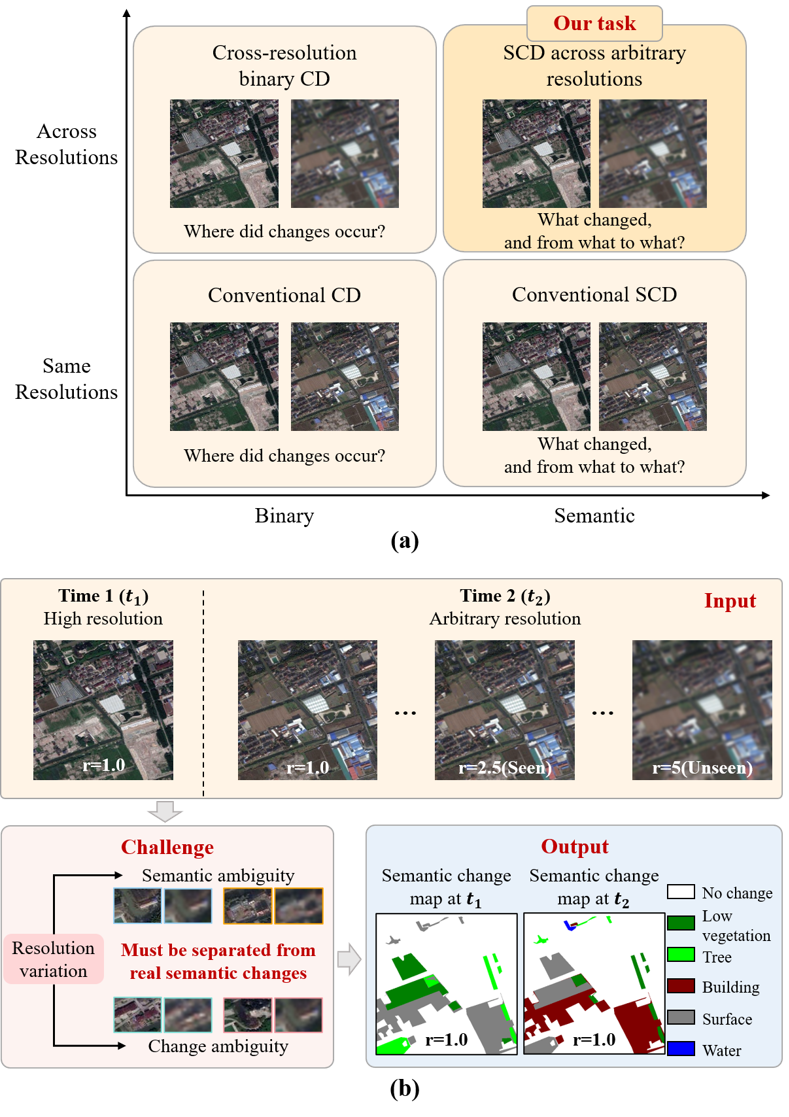}
    \caption{Illustration of semantic change detection across arbitrary resolutions.
    (a) Comparison of conventional CD, conventional SCD, cross-resolution binary CD, and the proposed task.
    (b) SCD across arbitrary resolutions, including seen and unseen resolution ratios. Resolution variations can introduce semantic ambiguity and pseudo-changes, making it difficult to identify real semantic changes. The objective is to produce reliable bi-temporal semantic change maps that identify changed regions and their semantic categories before and after change.}
    \label{fig:teaser}
\end{figure}

\begin{figure*}[t]
    \centering
    \includegraphics[width=0.98\linewidth]{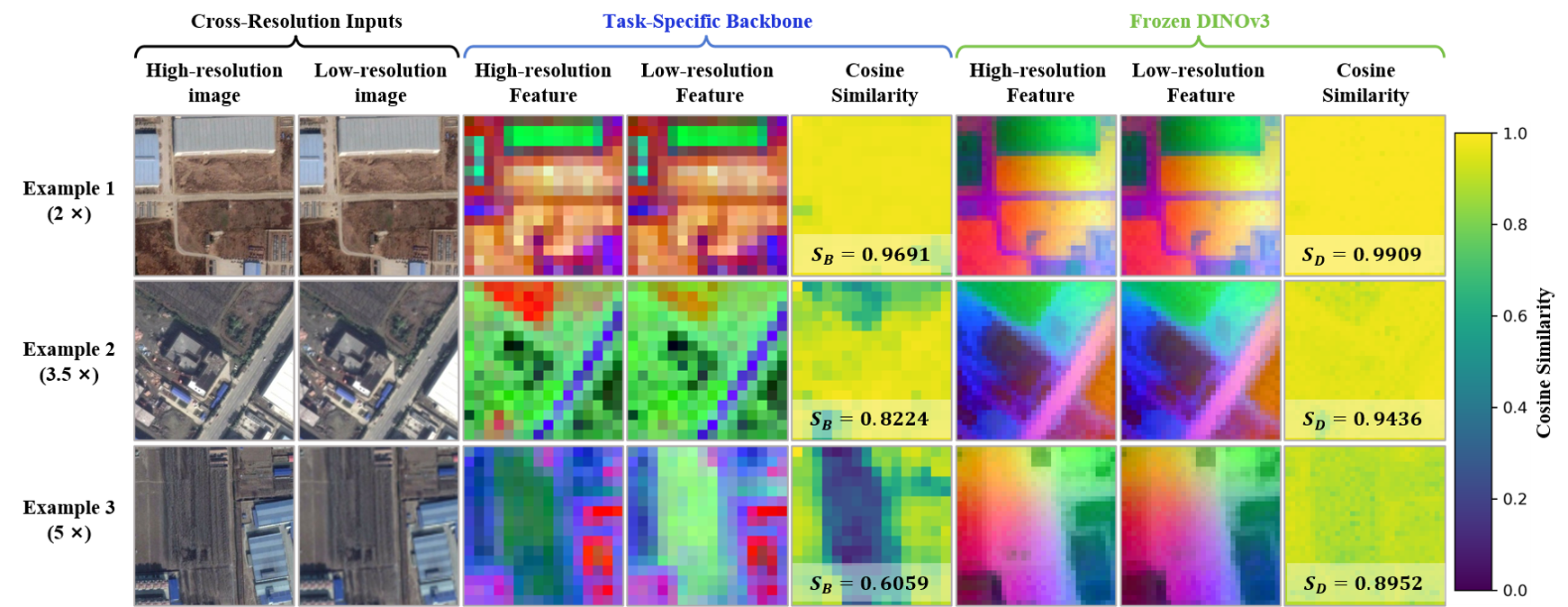}
    \caption{Cross-resolution feature consistency comparison between task-specific backbone features and frozen DINOv3 features. Each row presents high- and low-resolution versions of the same single-temporal scene to exclude real temporal changes. Compared with task-specific features, DINOv3 features preserve more consistent spatial structures and maintain higher cross-resolution similarity as the resolution gap increases, suggesting their potential as complementary semantic priors under resolution variations.}
    \label{motivation}
\end{figure*}

Remote sensing image interpretation aims to extract semantic information and temporal variations from Earth observation imagery~\cite{TPAMI_RS1, TPAMI_RS_SEG1, rs_application, tpami_seg2}. Among various interpretation tasks, change detection (CD) identifies land-cover changes between bi-temporal observations and has been extensively studied~\cite{TPAMIdubo, TIPdubo, TPAMI_XGS, TPAMI_Liuqiang}. However, conventional binary CD only determines whether changes occur, without revealing the semantic transitions associated with these changes. Semantic change detection (SCD) extends CD by simultaneously identifying changed regions and recognizing land-cover categories before and after change, providing a more comprehensive understanding of land-cover evolution~\cite{Second,BiSRNet,DynamicEarthNet}.\par
Existing SCD methods have achieved promising performance through bi-temporal feature learning and semantic-change interaction mechanisms~\cite{Second, DynamicEarthNet, Change3D, BiSRNet, cdsc, SCanNet}. However, these methods generally assume that bi-temporal images share identical spatial resolutions. This assumption is often violated in practical remote sensing applications, where observations acquired from different sensors or imaging configurations may exhibit different spatial resolutions. Under resolution variations, identical land-cover objects may present inconsistent spatial details and visual appearances across temporal observations, leading to unreliable semantic interpretation and change identification. Therefore, this paper investigates the problem of identifying semantic changes across arbitrary resolutions.\par
Figure~\ref{fig:teaser} illustrates the relationship between the proposed task and existing change detection settings. Conventional SCD focuses on semantic transition understanding under the same-resolution condition, whereas existing cross-resolution CD methods mainly investigate binary change localization under resolution variations~\cite{rdenet,srcdnet,racdnet}. In contrast, identifying semantic changes across arbitrary resolutions requires determining not only whether changes occur but also how land-cover categories evolve between bi-temporal observations with arbitrary resolution differences. Such resolution variations introduce three representation-level challenges. First, semantic representation discrepancy occurs because resolution degradation alters the appearance and feature representation of identical land-cover objects. Second, change response distortion arises when resolution variations generate pseudo-changes or weaken genuine temporal changes. Third, these issues may further cause semantic-change inconsistency, where semantic predictions disagree with change decisions. Addressing these challenges requires reliable semantic representations, discriminative change representations, and effective semantic-change interaction.\par
To obtain resolution-consistent representations, foundation models pretrained on large-scale image collections provide a promising source of transferable semantic priors. Figure~\ref{motivation} compares task-specific backbone features with frozen DINOv3~\cite{dinov3} features extracted from identical single-temporal scenes under different resolutions. As the resolution gap increases, DINOv3 features maintain more coherent spatial structures and higher cross-resolution cosine similarity than task-specific features. This observation indicates that foundation-model representations contain relatively stable semantic structures under resolution variations. However, such generic representations are not directly optimized for SCD and may lack task-specific discrimination for semantic prediction and change reasoning. Therefore, effectively integrating foundation-model priors with task-specific representations is essential for reliable semantic change identification across arbitrary resolutions.\par
To address these challenges, a unified framework is proposed by exploiting the complementary characteristics of task-specific representations and foundation-model priors. Specifically, the Semantic Fusion Module (SFM) integrates task-specific features with resolution-consistent semantic priors to alleviate semantic representation discrepancy. The Change Enhancement Module (CEM) incorporates complementary change information to refine change representations by suppressing resolution-induced distortions while preserving genuine temporal variations. Furthermore, the Semantic-Change Calibration Module (SCCM) establishes bidirectional interactions between semantic and change representations to improve their consistency for reliable semantic change prediction.\par
To evaluate this emerging task, a cross-resolution SCD evaluation protocol is established on three benchmark datasets: SECOND~\cite{Second}, JL1~\cite{cdsc}, and Landsat-SCD~\cite{landsat_scd}. The protocol introduces continuous resolution variations by degrading one temporal image while keeping the other unchanged. It evaluates semantic change identification under both seen resolution ratios and unseen ratios beyond the training range.\par
The main contributions of this paper are summarized as follows:
\begin{itemize}
\item The task of identifying semantic changes across arbitrary resolutions is introduced, together with a corresponding evaluation protocol on three benchmarks.
\item A unified framework is proposed with the SFM and CEM for resolution-robust semantic and change representation learning.
\item The SCCM is developed for bidirectional calibration between semantic and change representations.
\item Extensive experiments demonstrate consistent improvements over existing methods across different datasets and resolution settings.
\end{itemize}

%% file: sec/2_formatting.tex
\section{Related Work}

\subsection{Semantic Change Detection}

Remote sensing semantic change detection aims to identify changed regions and recognize the semantic categories before and after changes. Early studies mainly rely on Siamese feature extraction~\cite{Second, BiSRNet}, semantic classification~\cite{scdnet, tipdubo_scd}, and multi-task learning frameworks~\cite{ChangeMask, BGSNet, cvpr_multitask1}. ASN~\cite{Second} adopts asymmetric Siamese networks to address different land-cover distributions between bi-temporal images, while SCDNet~\cite{scdnet} develops an end-to-end framework for joint change localization and semantic prediction. ChangeMask~\cite{ChangeMask} further integrates semantic segmentation and binary change detection within a unified architecture.\par
Recent studies focus on modeling semantic relationships between bi-temporal observations and improving the consistency between semantic prediction and change detection. Bi-SRNet~\cite{BiSRNet} performs single-temporal and cross-temporal semantic reasoning to enhance land-cover representation, while SCanNet~\cite{SCanNet} explicitly models spatial dependencies, temporal correlations, and semantic transitions. CdSC~\cite{cdsc} preserves semantic consistency through cross-temporal difference learning, and HGINet~\cite{hginet} explores hierarchical interaction between semantic and difference features. ECMCNet~\cite{ECMCNet} and BT-SCD~\cite{BT_SCD} further improve the collaboration between semantic segmentation and change detection. More recently, visual foundation models \cite{dinov3, SAM, change2, SATMAE, tpami_founda1, remoteclip, tpami_founda4, tpami_founda3, tpami_founda2} have also been introduced into SCD, leveraging pretrained representations to enhance semantic prediction and change reasoning \cite{SCD_VD2, SCD_VD1}. Although these methods have advanced semantic-transition modeling, they are mainly developed under the assumption of resolution-consistent bi-temporal images, leaving cross-resolution semantic change detection unexplored.

\subsection{Cross-Resolution Change Detection}
Cross-resolution change detection investigates binary change identification between bi-temporal images with different spatial resolutions \cite{multi_resolution_mapping,continuous_crcd,srcdnet, esr_dmnet}. Early methods mainly address resolution discrepancy through image reconstruction and feature mapping. Multi-resolution change detection~\cite{multi_resolution_mapping} learns comparable representations from observations with different spatial resolutions. SRCDNet~\cite{srcdnet} jointly performs super-resolution reconstruction and change detection, while ESR-DMNet~\cite{esr_dmnet} improves change discrimination through enhanced reconstruction and metric learning. However, reconstruction-based strategies may introduce artificial details and propagate reconstruction errors into change analysis.\par
Recent studies shift from image-level reconstruction toward feature-level alignment and resolution-aware representation learning. MM-Trans~\cite{mm_trans} learns aligned representations from different-resolution inputs using multimodal transformers. Continuous cross-resolution CD~\cite{continuous_crcd} explores scale-invariant learning for continuously varying resolution ratios. DCILNet~\cite{dcilnet} and RDENet~\cite{rdenet} explicitly model spatial-resolution differences during feature learning, while RACDNet~\cite{racdnet} further investigates arbitrary-scale change detection through spatial-frequency modeling. Despite their effectiveness in binary change localization, these methods do not consider semantic categories before and after changes or the consistency between semantic transitions and change responses. Therefore, extending cross-resolution analysis from binary CD to semantic change detection remains an important yet challenging problem.

%% file: sec/3_finalcopy.tex
\begin{figure*}[t]
    \centering
    \includegraphics[width=1\linewidth]{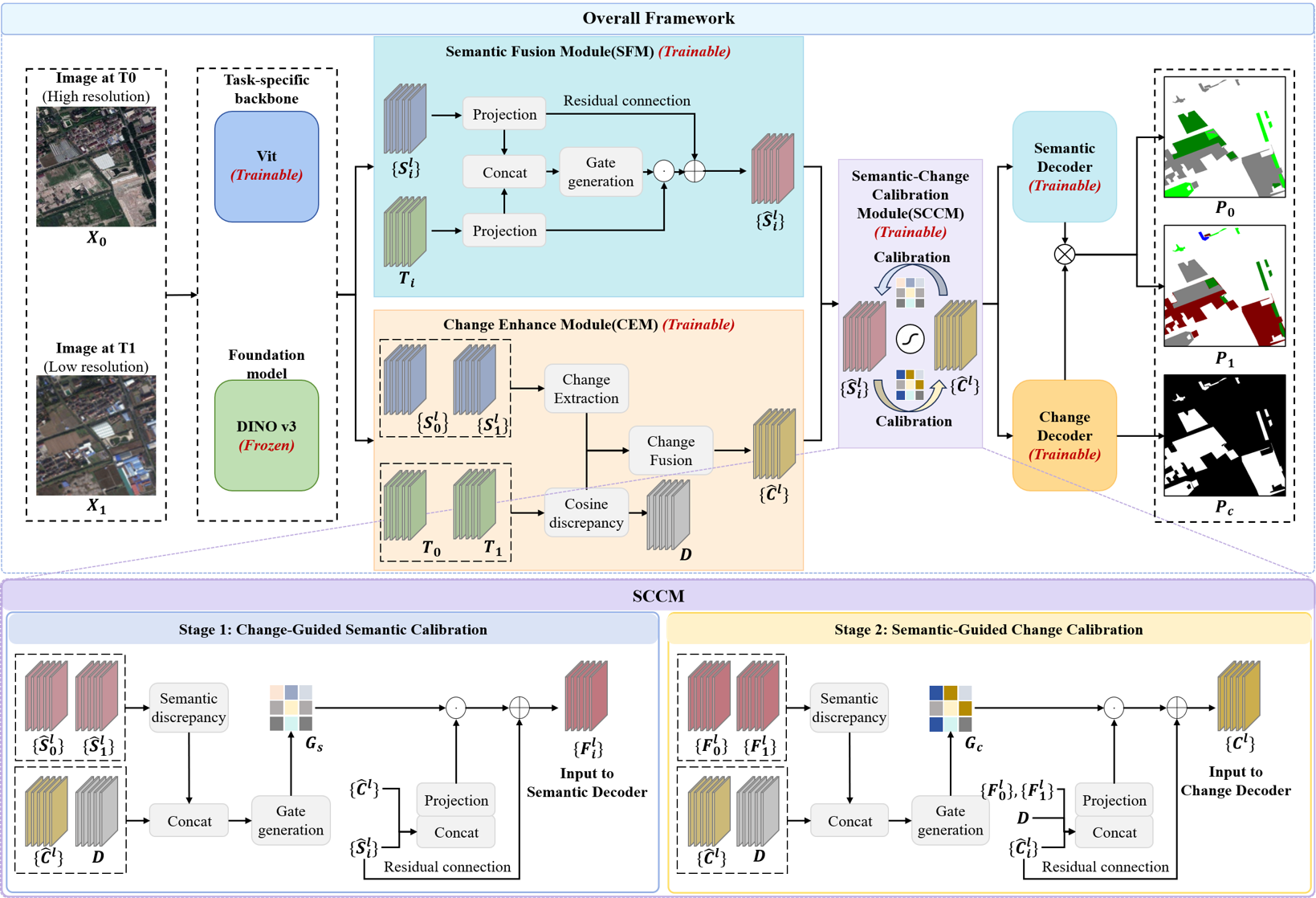}
    \caption{
    Overview of the proposed framework for identifying semantic changes across arbitrary resolutions. A task-specific backbone and a frozen DINOv3 encoder are employed to extract complementary semantic representations. The SFM integrates resolution-consistent semantic priors to alleviate semantic representation discrepancy. The CEM refines change representations by exploiting complementary temporal difference information. The SCCM performs bidirectional calibration between semantic and change representations to improve their consistency.
    }
    \label{framework}
\end{figure*}

\section{Method}
\label{sec:method}

Given a pair of bi-temporal remote sensing images with arbitrary resolution differences, the objective is to identify semantic changes while maintaining consistent semantic representations and reliable change responses. As illustrated in Figure~\ref{framework}, the proposed framework exploits the complementary characteristics of task-specific representations and foundation-model priors. \par
Specifically, a trainable task-specific backbone and a frozen DINOv3 encoder are employed to extract semantic representations from bi-temporal images. The task-specific backbone provides discriminative features for semantic prediction and change analysis, while DINOv3 provides resolution-consistent semantic priors. Based on these complementary representations, the SFM integrates semantic features to alleviate resolution-induced semantic representation discrepancy. Meanwhile, the CEM exploits task-specific difference features and foundation-model discrepancy information to refine change representations. Finally, the SCCM establishes bidirectional interactions between semantic and change representations, improving their consistency for reliable semantic change prediction. The calibrated semantic and change representations are decoded to generate bi-temporal semantic predictions $\mathbf{P}_0$ and $\mathbf{P}_1$, as well as an auxiliary binary change prediction $\mathbf{P}_{c}$. The final semantic change maps are obtained by jointly considering semantic predictions and change responses.

\subsection{Semantic Fusion Module}
Given the task-specific semantic features $\{\mathbf{S}_{0}^{l},\mathbf{S}_{1}^{l}\}$ extracted from the backbone and the corresponding DINOv3 features $\{\mathbf{T}_{0},\mathbf{T}_{1}\}$, SFM first projects them into a shared feature space:
\begin{equation}
\bar{\mathbf{S}}_{i}^{l}
=
\phi_s^l(\mathbf{S}_{i}^{l}),
\end{equation}

\begin{equation}
\bar{\mathbf{T}}_{i}^{l}
=
\phi_t^l(\mathbf{T}_{i}),
\end{equation}
where $i\in\{0,1\}$ denotes the temporal index, $l$ represents the feature level, and $\phi_s^l(\cdot)$ and $\phi_t^l(\cdot)$ denote convolutional projections that align feature dimensions and spatial sizes.\par

To adaptively select useful semantic priors from DINOv3 features, a spatially varying fusion gate is generated based on the interaction between the two feature sources:
\begin{equation}
\mathbf{G}_{i}^{l}
=
\sigma
\left(
\psi
\left(
[
\bar{\mathbf{S}}_{i}^{l},
\bar{\mathbf{T}}_{i}^{l}
]
\right)
\right),
\end{equation}
where $[\cdot,\cdot]$ denotes feature concatenation, $\psi(\cdot)$ represents a convolutional transformation, and $\sigma(\cdot)$ denotes the sigmoid activation function.\par

The fused semantic representation is obtained through gated residual fusion:
\begin{equation}
\hat{\mathbf{S}}_{i}^{l}
=
\bar{\mathbf{S}}_{i}^{l}
+
\mathbf{G}_{i}^{l}
\odot
\bar{\mathbf{T}}_{i}^{l},
\end{equation}
where $\odot$ denotes element-wise multiplication.

\subsection{Change Enhancement Module}
Given the task-specific semantic features $\mathbf{S}_{0}^{l}$ and $\mathbf{S}_{1}^{l}$, a task-specific change representation is first generated by measuring the temporal difference:
\begin{equation}
\mathbf{C}_{s}^{l}
=
\varphi^{l}
(
\mathbf{S}_{0}^{l},
\mathbf{S}_{1}^{l}
),
\end{equation}
where $\varphi^{l}(\cdot)$ denotes the feature difference operation followed by feature transformation.\par

To provide resolution-consistent change cues, the discrepancy between DINOv3 features is further calculated. Given the frozen DINOv3 features $\mathbf{T}_{0}$ and $\mathbf{T}_{1}$, the cosine discrepancy map is formulated as:
\begin{equation}
\mathbf{D}
=
1-
\frac{
\mathbf{T}_{0}\cdot\mathbf{T}_{1}
}
{
\|\mathbf{T}_{0}\|
\|\mathbf{T}_{1}\|
},
\end{equation}
where $\mathbf{D}$ represents the temporal discrepancy derived from foundation-model features, computed through channel-wise cosine similarity at each spatial location.\par

The task-specific change representation and DINOv3 discrepancy map are then integrated to obtain the enhanced change representation:
\begin{equation}
\hat{\mathbf{C}}^{l}
=
\rho^{l}
(
[
\mathbf{C}_{s}^{l},
\mathbf{D}
]
),
\end{equation}
where $\rho^{l}(\cdot)$ denotes the change enhancement operation. The discrepancy map $\mathbf{D}$ is spatially resized to match the corresponding feature level before fusion.

\subsection{Semantic-Change Calibration Module}
Although SFM and CEM improve semantic and change representations, semantic predictions and change responses may still be inconsistent. To address this issue, SCCM sequentially performs change-guided semantic calibration and semantic-guided change calibration, enabling bidirectional interactions between the two representations.

Given the fused semantic representations $\hat{\mathbf{S}}_{i}^{l}$, enhanced change representation $\hat{\mathbf{C}}^{l}$, and foundation-model discrepancy map $\mathbf{D}$, the overall process is formulated as:

\begin{equation}
\{\mathbf{F}_{i}^{l}\}_{i=0}^{1},\mathbf{C}^{l}
=
\mathrm{SCCM}
\left(
\{\hat{\mathbf{S}}_{i}^{l}\}_{i=0}^{1},
\hat{\mathbf{C}}^{l},\mathbf{D}
\right).
\end{equation}

\subsubsection{Change-Guided Semantic Calibration}

The semantic relation is characterized by cosine and absolute discrepancies, defined as
$\mathbf{D}_{s}^{l}
=1-\cos(\hat{\mathbf{S}}_{0}^{l},\hat{\mathbf{S}}_{1}^{l})$
and
$\mathbf{A}_{s}^{l}
=|\hat{\mathbf{S}}_{0}^{l}-\hat{\mathbf{S}}_{1}^{l}|$,
respectively. These discrepancies are combined with the enhanced change representation and foundation-model discrepancy map to generate the semantic calibration weight:

\begin{equation}
\mathbf{G}_{s}^{l}
=
\sigma
\left(
\psi_s
\left(
[
\mathbf{A}_{s}^{l},
\hat{\mathbf{C}}^{l},
\mathbf{D}_{s}^{l},
\mathbf{D}
]
\right)
\right),
\end{equation}
where $\psi_s(\cdot)$ denotes the semantic gate generation operation. The semantic residual information is obtained by:
\begin{equation}
\Delta \mathbf{S}_{i}^{l}
=
\phi_s
(
[
\hat{\mathbf{S}}_{i}^{l},
\hat{\mathbf{C}}^{l}
]
),
\end{equation}
and the calibrated semantic representation is updated as:
\begin{equation}
\mathbf{F}_{i}^{l}
=
\hat{\mathbf{S}}_{i}^{l}
+
\gamma_s
\mathbf{G}_{s}^{l}
\odot
\Delta \mathbf{S}_{i}^{l},
\end{equation}
where $\gamma_s$ is a learnable calibration coefficient.

\subsubsection{Semantic-Guided Change Calibration}

The calibrated semantic representations $\mathbf{F}_{0}^{l}$ and $\mathbf{F}_{1}^{l}$ are used to refine the change representation. Their absolute semantic discrepancy is defined as
$\mathbf{A}_{c}^{l}
=
|\mathbf{F}_{0}^{l}-\mathbf{F}_{1}^{l}|$.
The change calibration weight is computed as:

\begin{equation}
\mathbf{G}_{c}^{l}
=
\sigma
\left(
\psi_c
\left(
[
\hat{\mathbf{C}}^{l},
\mathbf{A}_{c}^{l},
\mathbf{D}
]
\right)
\right),
\end{equation}
where $\psi_c(\cdot)$ represents the change gate generation operation. The change residual is calculated by:

\begin{equation}
\Delta \mathbf{C}^{l}
=
\phi_c
(
[
\hat{\mathbf{C}}^{l},
\mathbf{F}_{0}^{l},
\mathbf{F}_{1}^{l},
\mathbf{D}
]
),
\end{equation}
and the refined change representation is obtained as:

\begin{equation}
\mathbf{C}^{l}
=
\hat{\mathbf{C}}^{l}
+
\gamma_c
\mathbf{G}_{c}^{l}
\odot
\Delta \mathbf{C}^{l}.
\end{equation}

\subsection{Loss Function}
Given a bi-temporal input pair, the framework produces semantic predictions
$\mathbf{Q}_0,\mathbf{Q}_1\in[0,1]^{H\times W\times C}$ and an auxiliary binary
change prediction $\mathbf{P}_{c}\in[0,1]^{H\times W}$. Let $\mathbf{Y}_0$ and
$\mathbf{Y}_1$ denote the semantic labels, and $\mathbf{Y}_{c}$ the binary
change label. The overall objective is
\begin{equation}
\mathcal{L}
=
\mathcal{L}_{seg}
+
\mathcal{L}_{cd}
+
\mathcal{L}_{scc}.
\end{equation}

\textbf{Semantic Segmentation Loss.}
Semantic predictions are supervised over changed regions by
\begin{equation}
\mathcal{L}_{seg}
=
-\frac{1}{N_c}
\sum_{u\in\Omega_c}
\sum_{i=0}^{1}
\mathbf{y}_i(u)^{\top}\log\mathbf{q}_i(u),
\end{equation}
where $\Omega_c=\{u\mid y_c(u)=1\}$ and $N_c=|\Omega_c|$.

\textbf{Binary Change Detection Loss.}
The auxiliary change prediction is optimized with weighted binary cross-entropy:
\begin{equation}
\begin{aligned}
\mathcal{L}_{cd}
={}&
-\frac{1}{HW}
\sum_{u\in\Omega}
\Big[
w^{+}y_c(u)\log p_c(u) \\
&\quad+
w^{-}(1-y_c(u))\log(1-p_c(u))
\Big],
\end{aligned}
\end{equation}
where $w^{+}=0.75$ and $w^{-}=0.25$ denote the weights for changed and
unchanged pixels, respectively.

\textbf{Semantic-Change Consistency Loss.}
To enforce semantic consistency in unchanged regions and distinction in changed regions,
let $\mathbf{Q}_i^{u}=\mathbf{Q}_i\odot(1-\mathbf{Y}_c)$ and
$\mathbf{Q}_i^{c}=\mathbf{Q}_i\odot\mathbf{Y}_c$. The consistency loss is defined as
\begin{equation}
\mathcal{L}_{scc}
=
\alpha\left[1-\cos\left(\mathbf{Q}_0^{u},\mathbf{Q}_1^{u}\right)\right]
+
(1-\alpha)\cos\left(\mathbf{Q}_0^{c},\mathbf{Q}_1^{c}\right),
\end{equation}
where $\cos(\cdot,\cdot)$ denotes cosine similarity between the flattened
masked predictions and $\alpha$ controls the relative contributions of the
two terms.

%% file: sec/4_experiment.tex
\begin{table*}[!ht]
\centering
\caption{Resolution ratio configurations for cross-resolution SCD evaluation.
Training ratios are randomly sampled from continuous intervals, while fixed ratios are used for testing.}
\label{tab:resolution_setting}
\small
\setlength{\tabcolsep}{5pt}
\renewcommand{\arraystretch}{1.0}

\begin{tabular*}{\textwidth}{@{\extracolsep{\fill}}lcccc@{}}
\toprule
Dataset & Training $r$ & Validation & Seen Test $r$ & Unseen Test $r$ \\
\midrule

SECOND
& $[1.0,4.0]$
& \multirow{3}{*}{\shortstack[c]{
50\% same \\
25\% pre-$2\times$; 25\% post-$2\times$
}}
& $1.0,\ 2.5,\ 3.5,\ 4.0$
& $4.5,\ 5.0$ \\

JL1
& $[1.0,3.0]$
&
& $1.0,\ 1.5,\ 3.0$
& $3.5,\ 4.0$ \\

Landsat-SCD
& $[1.0,2.0]$
&
& $1.0,\ 1.5,\ 2.0$
& $2.5,\ 3.0$ \\

\bottomrule
\end{tabular*}
\end{table*}

\begin{table*}[t]
\centering
\caption{Quantitative comparisons on SECOND, JL1, and Landsat-SCD under seen and unseen resolution settings. Best and second-best results are highlighted in bold and underlined, respectively.}
\label{tab:comparison_results}
\footnotesize
\setlength{\tabcolsep}{2pt}
\renewcommand{\arraystretch}{1.0}
\resizebox{\textwidth}{!}{
\begin{tabular}{l|ccc|ccc|ccc|ccc|ccc|ccc}
\toprule
\multirow{3}{*}{Method}
& \multicolumn{6}{c|}{SECOND}
& \multicolumn{6}{c|}{JL1}
& \multicolumn{6}{c}{Landsat-SCD} \\
\cmidrule(lr){2-7}
\cmidrule(lr){8-13}
\cmidrule(lr){14-19}
& \multicolumn{3}{c|}{Seen}
& \multicolumn{3}{c|}{Unseen}
& \multicolumn{3}{c|}{Seen}
& \multicolumn{3}{c|}{Unseen}
& \multicolumn{3}{c|}{Seen}
& \multicolumn{3}{c}{Unseen} \\
\cmidrule(lr){2-4}
\cmidrule(lr){5-7}
\cmidrule(lr){8-10}
\cmidrule(lr){11-13}
\cmidrule(lr){14-16}
\cmidrule(lr){17-19}
& mIoU & SeK & F1
& mIoU & SeK & F1
& mIoU & SeK & F1
& mIoU & SeK & F1
& mIoU & SeK & F1
& mIoU & SeK & F1 \\
\midrule

BiSRNet (TGRS'22)
&72.26&21.26&61.21
&71.36&19.72&59.85
&80.41&44.02&80.66
&78.81&40.32&78.44
&82.46&42.86&81.00
&81.07&39.44&79.03 \\

SILI (TGRS'23)
&62.11&7.62&47.78
&58.90&4.52&43.33
&78.04&40.59&79.52
&76.33&37.20&77.52
&84.20&47.25&83.39
&82.56&43.08&81.19 \\

SCanNet (TGRS'24)
&71.81&21.01&61.35
&70.68&19.32&59.82
&62.98&15.10&58.83
&62.02&13.50&56.87
&85.62&50.70&84.80
&84.07&46.54&82.72 \\

SCD-SAM (TGRS'24)
&64.83&9.84&49.64
&58.16&2.98&40.66
&50.15&6.29&43.79
&46.44&5.82&41.94
&64.56&6.38&50.79
&63.82&5.00&49.09 \\

CdSC (TGRS'24)
&70.94&18.99&59.41
&70.32&18.06&58.59
&85.04&55.21&\underline{86.43}
&83.80&\underline{52.25}&\underline{85.12}
&\underline{87.28}&\underline{54.73}&\underline{86.29}
&\underline{86.05}&\underline{51.27}&\underline{84.71} \\

ECMCNet (TGRS'25)
&\underline{72.61}&21.60&61.58
&71.72&20.10&60.26
&69.25&18.79&60.88
&68.15&16.40&58.51
&80.29&37.58&77.87
&79.61&35.94&76.84 \\

BGSNet (ISPRS'25)
&69.41&20.25&60.64
&68.63&19.06&59.51
&83.51&52.77&85.67
&82.13&49.59&84.14
&83.70&46.32&82.22
&82.68&43.71&80.75 \\

BT-SCD (TNNLS'25)
&72.44&21.61&61.92
&71.38&19.90&60.39
&69.65&22.26&64.41
&68.07&19.59&62.00
&84.59&48.07&83.71
&83.42&45.03&82.19 \\

Change3D (CVPR'25)
&72.15&21.54&61.87
&70.92&19.59&60.11
&80.98&46.70&82.58
&79.61&43.71&80.92
&86.34&52.61&85.69
&83.48&45.16&82.07 \\

DEO (CVPR'26)
&72.45&\underline{22.46}&\underline{63.03}
&\underline{71.74}&\underline{21.24}&\underline{61.96}
&\underline{85.53}&\underline{55.62}&86.21
&\underline{84.20}&52.11&84.51
&83.85&45.83&82.27
&83.00&43.59&81.05 \\

\midrule
\textbf{Ours}
&\textbf{73.84}&\textbf{24.82}&\textbf{64.96}
&\textbf{72.93}&\textbf{23.20}&\textbf{63.64}
&\textbf{86.36}&\textbf{58.67}&\textbf{87.93}
&\textbf{85.14}&\textbf{55.71}&\textbf{86.71}
&\textbf{88.99}&\textbf{60.51}&\textbf{89.09}
&\textbf{87.23}&\textbf{55.40}&\textbf{87.00} \\

\bottomrule
\end{tabular}
}
\end{table*}

\section{Experiments}
\subsection{Experimental Setup}

\textbf{Datasets and Resolution Settings.}
Experiments are conducted on three semantic change detection benchmarks: SECOND~\cite{Second}, JL1~\cite{cdsc}, and Landsat-SCD~\cite{landsat_scd}. Since existing SCD benchmarks mainly provide same-resolution bi-temporal images, cross-resolution samples are generated by degrading one temporal image while keeping the other unchanged. Given a degradation ratio $r$, the selected image is first Gaussian-blurred, downsampled by a factor of $r$ using area interpolation, and then resized to its original dimensions. This produces bi-temporal inputs with identical dimensions but different effective spatial resolutions. \par
During training, image pairs are randomly sampled as unchanged, pre-temporal degraded, or post-temporal degraded with probabilities of 0.30, 0.35, and 0.35, respectively. Degradation ratios are continuously sampled from dataset-specific ranges. The validation set follows a fixed distribution of 50\% unchanged, 25\% pre-temporal degraded, and 25\% post-temporal degraded samples, with a degradation ratio of $2\times$. During testing, fixed ratios are adopted, with separate pre- and post-temporal degradation subsets for each $r>1$. Seen ratios fall within the training range, while unseen ratios exceed its maximum to assess generalization under larger resolution discrepancies. Detailed configurations are provided in Table~\ref{tab:resolution_setting}.

\textbf{Evaluation Metrics.}
Following previous SCD studies, mean intersection-over-union (mIoU), F1-score, and SeK are adopted for evaluation. mIoU and F1-score measure the accuracy of semantic change identification, while SeK evaluates the consistency between semantic transitions and change detection results. Higher values indicate better performance. \par
\textbf{Implementation Details.}
All experiments are implemented in PyTorch and conducted on a single NVIDIA RTX 4090 GPU. The model is optimized using AdamW with an initial learning rate of $1\times10^{-4}$ and a weight decay of $1\times10^{-2}$. A polynomial learning rate decay strategy is adopted during training. Random rotation and flipping are applied for data augmentation. The training epochs for SECOND, JL1, and Landsat-SCD are set to 50, 100, and 200, respectively. The DINOv3 encoder is frozen during training, while the remaining components are jointly optimized.

\begin{table*}[t]
\centering
\caption{Generalization across different resolution degradation operators on the SECOND unseen test set. Original denotes the default degradation setting. Best and second-best results are highlighted in bold and underlined, respectively.}
\label{tab:operator_generalization}
\setlength{\tabcolsep}{3pt}
\renewcommand{\arraystretch}{1.0}
\resizebox{\textwidth}{!}{
\begin{tabular}{l|ccc|ccc|ccc|ccc|ccc}
\toprule
\multirow{2}{*}{Method}
& \multicolumn{3}{c|}{Original}
& \multicolumn{3}{c|}{Area}
& \multicolumn{3}{c|}{Bicubic}
& \multicolumn{3}{c|}{Bilinear}
& \multicolumn{3}{c}{Lanczos} \\
\cmidrule(lr){2-4}
\cmidrule(lr){5-7}
\cmidrule(lr){8-10}
\cmidrule(lr){11-13}
\cmidrule(lr){14-16}
& mIoU & SeK & F1
& mIoU & SeK & F1
& mIoU & SeK & F1
& mIoU & SeK & F1
& mIoU & SeK & F1 \\
\midrule

BiSRNet (TGRS'22)
&71.36&19.72&59.85
&71.62&20.27&60.45
&69.61&17.52&57.82
&70.14&18.21&58.49
&69.64&17.55&57.85 \\

CdSC (TGRS'24)
&70.32&18.06&58.59
&70.82&19.16&59.89
&69.88&17.76&58.55
&70.14&18.14&58.93
&69.89&17.77&58.56 \\

ECMCNet (TGRS'25)
&71.72&20.10&60.26
&\underline{72.05}&20.63&60.69
&70.37&18.13&58.15
&70.87&18.82&58.84
&70.40&18.17&58.19 \\

BT-SCD (TNNLS'25)
&71.38&19.90&60.39
&71.57&20.21&60.67
&69.71&17.42&58.09
&70.21&18.14&58.76
&69.73&17.44&58.11 \\

Change3D (CVPR'25)
& 70.92 & 19.59 & 60.11
& 71.22 & 19.99 & 60.47
& 67.99 & 15.73 & 56.20
& 68.81 & 16.73 & 57.25
& 68.02 & 15.76 & 56.24
\\

DEO (CVPR'26)
&\underline{71.74}&\underline{21.24}&\underline{61.96}
&71.77&\underline{21.34}&\underline{62.02}
&\underline{70.44}&\underline{19.16}&\underline{60.00}
&\underline{71.00}&\underline{19.75}&\underline{60.52}
&\underline{70.47}&\underline{19.21}&\underline{60.02} \\

\midrule

\textbf{Ours}
&\textbf{72.93}&\textbf{23.20}&\textbf{63.64}
&\textbf{72.95}&\textbf{23.22}&\textbf{63.63}
&\textbf{72.00}&\textbf{21.58}&\textbf{62.09}
&\textbf{72.26}&\textbf{22.02}&\textbf{62.51}
&\textbf{71.99}&\textbf{21.58}&\textbf{62.10} \\

\bottomrule
\end{tabular}
}
\end{table*}

\begin{table*}[t]
\centering
\caption{Ablation study of SFM, CEM, and SCCM on SECOND, JL1, and Landsat-SCD under seen and unseen resolution settings.}
\label{tab:ablation}
\footnotesize
\setlength{\tabcolsep}{3pt}
\renewcommand{\arraystretch}{1.0}
\resizebox{\textwidth}{!}{
\begin{tabular}{ccc|ccc|ccc|ccc|ccc|ccc|ccc}
\toprule
\multirow{3}{*}{SFM}
& \multirow{3}{*}{CEM}
& \multirow{3}{*}{SCCM}
& \multicolumn{6}{c|}{SECOND}
& \multicolumn{6}{c|}{JL1}
& \multicolumn{6}{c}{Landsat-SCD} \\
\cmidrule(lr){4-9}
\cmidrule(lr){10-15}
\cmidrule(lr){16-21}

& & 
& \multicolumn{3}{c|}{Seen}
& \multicolumn{3}{c|}{Unseen}
& \multicolumn{3}{c|}{Seen}
& \multicolumn{3}{c|}{Unseen}
& \multicolumn{3}{c|}{Seen}
& \multicolumn{3}{c}{Unseen} \\
\cmidrule(lr){4-6}
\cmidrule(lr){7-9}
\cmidrule(lr){10-12}
\cmidrule(lr){13-15}
\cmidrule(lr){16-18}
\cmidrule(lr){19-21}

& & 
& mIoU & SeK & F1
& mIoU & SeK & F1
& mIoU & SeK & F1
& mIoU & SeK & F1
& mIoU & SeK & F1
& mIoU & SeK & F1 \\
\midrule

\ding{55} & \ding{55} & \ding{55}
&73.14&23.16&63.12
&72.45&21.86&62.10
&84.77&54.98&86.01
&83.75&51.82&84.75
&86.24&51.32&84.43
&84.86&47.58&82.57 \\

\ding{51} & \ding{55} & \ding{55}
&73.36&23.28&63.24
&72.49&21.99&62.28
&85.18&55.46&86.43
&83.91&52.57&85.15
&87.36&54.72&86.12
&86.15&51.23&84.48 \\

\ding{51} & \ding{51} & \ding{55}
&73.60&23.74&63.63
&72.61&22.06&62.32
&85.31&56.12&86.94
&84.26&53.36&85.62
&87.95&56.25&86.67
&86.68&52.59&85.01 \\

\ding{51} & \ding{51} & \ding{51}
&\textbf{73.84}&\textbf{24.82}&\textbf{64.96}
&\textbf{72.93}&\textbf{23.20}&\textbf{63.64}
&\textbf{86.36}&\textbf{58.67}&\textbf{87.93}
&\textbf{85.14}&\textbf{55.71}&\textbf{86.71}
&\textbf{88.99}&\textbf{60.51}&\textbf{89.09}
&\textbf{87.23}&\textbf{55.40}&\textbf{87.00} \\

\bottomrule
\end{tabular}
}
\end{table*}

\begin{figure}[t]
    \centering
    \includegraphics[width=\linewidth]{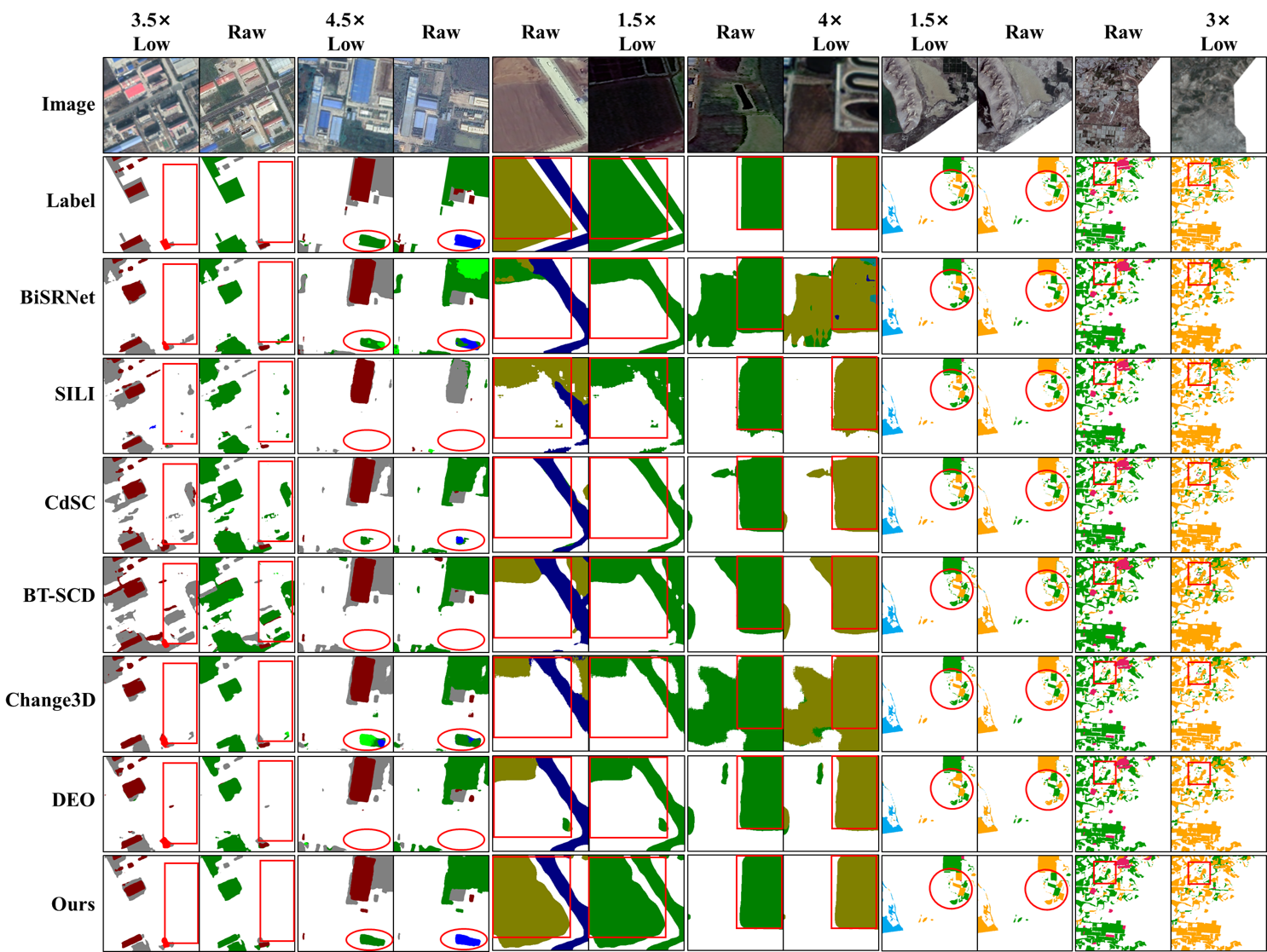}
    \caption{
    Qualitative comparison under different resolution variations.
    }
    \label{fig:qualitative}
\end{figure}

\begin{figure}[t]
    \centering
    \includegraphics[width=1\linewidth]{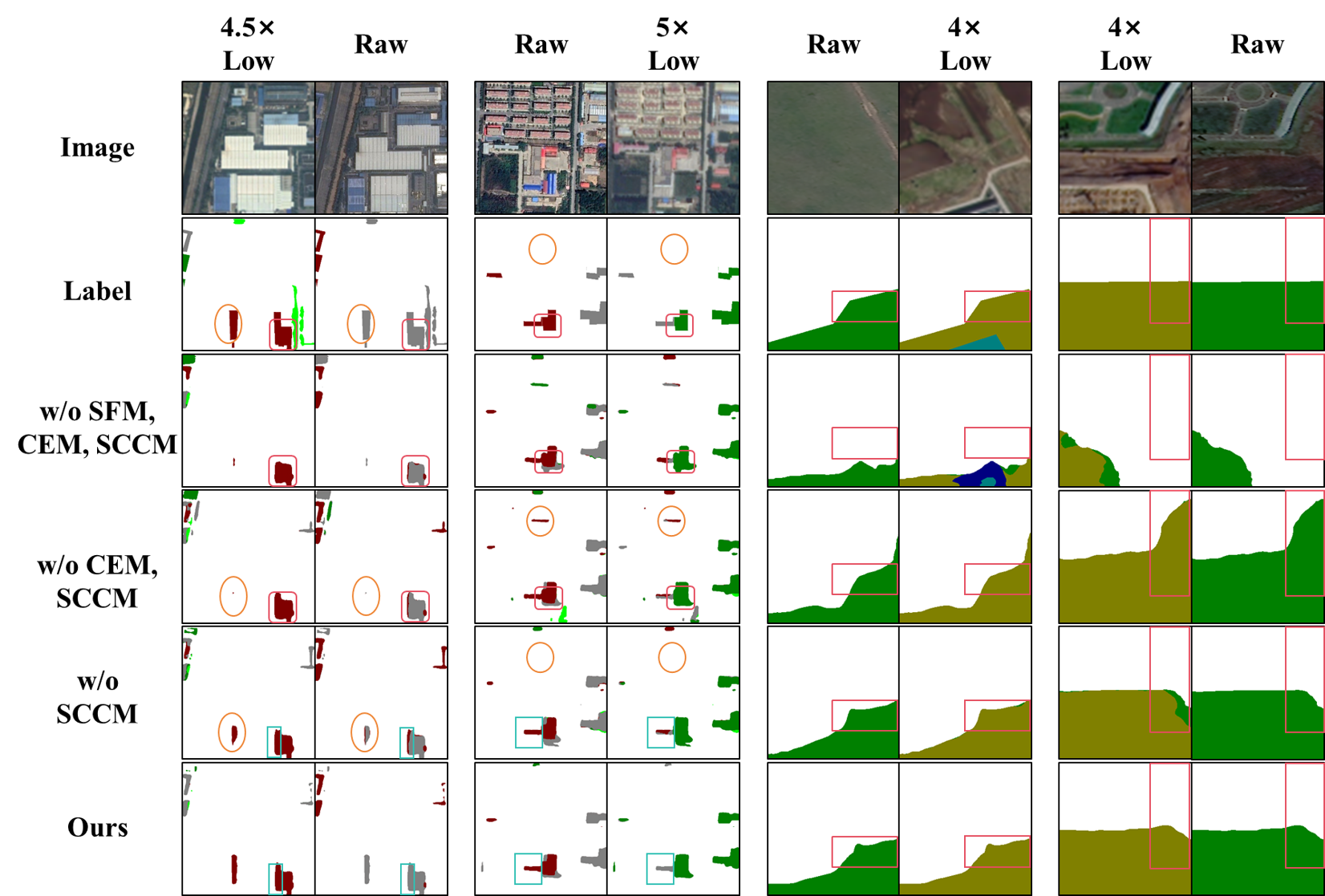}
    \caption{
    Qualitative ablation results of different component configurations on the SECOND dataset.
    }
    \label{fig:ablation_SECOND}
\end{figure}

\subsection{Comparison with State-of-the-Art Methods}
\textbf{Quantitative Comparison.}Eight representative SCD methods, one cross-resolution binary CD method, and one foundation-model-based approach are compared, including BiSRNet~\cite{BiSRNet}, SILI~\cite{continuous_crcd}, SCanNet~\cite{SCanNet}, CdSC~\cite{cdsc}, ECMCNet~\cite{ECMCNet}, SCD-SAM~\cite{SCD_VD2}, Change3D~\cite{Change3D}, BGSNet~\cite{BGSNet}, BT-SCD~\cite{BT_SCD}, and DEO~\cite{DEO}. To enable SCD evaluation, SILI is equipped with the same semantic segmentation decoder as the proposed method while retaining its original change detection branch, whereas DEO is equipped with the same semantic segmentation and change detection decoders as the proposed method. All methods are evaluated under the proposed cross-resolution protocol.\par

Table~\ref{tab:comparison_results} reports the quantitative results on SECOND, JL1, and Landsat-SCD. The proposed framework consistently achieves the best performance under both seen and unseen resolution settings. Compared with the strongest competing F1-scores, the proposed framework improves the F1-score from 63.03\%/61.96\% to 64.96\%/63.64\% on SECOND, from 86.43\%/85.12\% to 87.93\%/86.71\% on JL1, and from 86.29\%/84.71\% to 89.09\%/87.00\% on Landsat-SCD under seen/unseen settings, respectively. These results demonstrate that the proposed framework effectively mitigates resolution-induced semantic ambiguity and change distortion while maintaining reliable semantic change identification beyond the training resolution range.\par

\textbf{Qualitative Comparison.}
Fig.~\ref{fig:qualitative} presents qualitative comparisons between the proposed framework and existing methods under different resolution variations. Existing SCD methods often suffer from resolution-induced semantic ambiguity, leading to inaccurate land-cover predictions and inconsistent semantic transitions. Meanwhile, methods originally designed for cross-resolution binary CD primarily focus on change localization rather than semantic transition identification. In contrast, the proposed framework generates more accurate bi-temporal semantic maps and more complete change regions, particularly under larger resolution discrepancies. These results demonstrate the effectiveness of SFM, CEM, and SCCM in stabilizing semantic representations, refining change responses, and improving semantic-change consistency.\par

\subsection{Generalization across Different Resolution Degradation Operators}
To further evaluate generalization under different resolution degradation processes, additional experiments are conducted on the SECOND unseen test set using four alternative interpolation operators: Area, Bicubic, Bilinear, and Lanczos. Table~\ref{tab:operator_generalization} reports the results. The proposed framework consistently achieves the best performance under all degradation operators, indicating that its effectiveness does not rely on a specific degradation strategy. Compared with DEO, the F1-score improves by 1.61, 2.09, 1.99, and 2.08 percentage points under Area, Bicubic, Bilinear, and Lanczos degradation, respectively. These results demonstrate that SFM, CEM, and SCCM effectively alleviate resolution-induced semantic ambiguity and change distortion under diverse resolution variations.

\subsection{Ablation Study}
Ablation experiments are conducted on SECOND, JL1, and Landsat-SCD to evaluate the contributions of SFM, CEM, and SCCM. Table~\ref{tab:ablation} reports the results under seen and unseen resolution settings.\par

Starting from the baseline without the proposed modules, introducing SFM consistently improves performance across all three datasets, demonstrating the benefits of integrating task-specific representations with foundation-model priors. Incorporating CEM brings further improvements by enhancing change representations and reducing resolution-induced distortions. The addition of SCCM further improves all evaluation metrics, confirming the effectiveness of bidirectional semantic-change calibration. Compared with the baseline, the complete framework improves the F1-score from 63.12\%/62.10\% to 64.96\%/63.64\% on SECOND, from 86.01\%/84.75\% to 87.93\%/86.71\% on JL1, and from 84.43\%/82.57\% to 89.09\%/87.00\% on Landsat-SCD under seen/unseen settings, respectively. These improvements demonstrate the complementary contributions of the three modules across different resolution conditions.\par

Fig.~\ref{fig:ablation_SECOND} presents qualitative comparisons among different ablation variants. Without SFM, semantic predictions are more susceptible to resolution-induced ambiguity. Incorporating CEM reduces false change responses and improves change completeness, while SCCM further enhances the consistency between semantic predictions and change responses. Consequently, the complete framework produces more accurate and coherent semantic change maps.

\section{Conclusion}
This paper investigates the problem of identifying semantic changes across arbitrary resolutions, where bi-temporal remote sensing images may exhibit different spatial resolutions. Different from conventional semantic change detection that assumes resolution-aligned observations, the proposed task requires distinguishing resolution-induced variations from real semantic transitions. To address this challenge, a unified framework is proposed by exploiting the complementary characteristics of task-specific representations and foundation-model priors. Specifically, SFM integrates resolution-consistent semantic information to improve semantic representation stability, CEM enhances change representations by suppressing resolution-induced distortions, and SCCM establishes semantic-change consistency through bidirectional calibration. Extensive experiments on three semantic change detection benchmarks under both seen and unseen resolution settings demonstrate the effectiveness of the proposed framework. The proposed task formulation and evaluation protocol provide a foundation for further research on semantic change understanding under realistic resolution variations.

\section*{LLM Usage Statement}
ChatGPT was used to assist with language editing and proofreading of selected parts of this manuscript, primarily to improve grammar, wording, and clarity of expression. All revised text was carefully reviewed by the authors, who take full responsibility for the scientific content and conclusions of this work.